\documentclass{article}
\usepackage[T1]{fontenc}
\usepackage{microtype}
\usepackage{graphicx}
\usepackage{hyperref}

\usepackage[preprint]{icml2027}
\usepackage{amsmath,amssymb,amsthm}
\usepackage{booktabs,multirow,array,colortbl}
\definecolor{purgeRow}{HTML}{D9EFE1}
\definecolor{highPruning}{HTML}{F3F3F3}
\usepackage{enumitem}
\usepackage{xfp}
\usepackage{pgfplots,pgfplotstable}
\pgfplotsset{compat=1.18}
\usepgfplotslibrary{groupplots}
\usepackage[capitalize,noabbrev]{cleveref}

\newcommand{\methodname}{PURGE}
\newcommand{\methodfullname}{Perturbative Unsupervised Reconstruction-Guided Elimination}
\newcommand{\scoreerror}[1]{{\scriptsize\(\,\pm#1\)}}


\DeclareMathOperator*{\argmin}{arg\,min}

\hypersetup{pdfsubject={Expert pruning for mixture-of-experts language models}}
\makeatletter
\ifdefined\ispreprint\icml@noticeprintedtrue\fi
\makeatother
\icmltitlerunning{PURGE: Extreme MoE Pruning with Functional Token Weighting}
\newcommand{\authoremail}[1]{\href{mailto:#1}{\small\texttt{#1}}}

\begin{document}
\twocolumn[
  \icmltitle{PURGE: Extreme MoE Pruning via Joint Reconstruction with Functional Token Weighting}
  \begin{icmlauthorlist}
    \begin{tabular*}{\textwidth}{@{\extracolsep{\fill}}cccc@{}}
      \icmlauthor{Ruslan Berdichevsky}{} &
      \icmlauthor{Oded Ovadia}{} &
      \icmlauthor{Elad Ben-Zaken}{} &
      \icmlauthor{Roei Zigelman}{} \\
      \authoremail{ruslan@dreamgroup.com} &
      \authoremail{odedov@dreamgroup.com} &
      \authoremail{elad@dreamgroup.com} &
      \authoremail{roei@dreamgroup.com}
    \end{tabular*}
  \end{icmlauthorlist}
  \vskip 0.3in
]

\begin{abstract}
Leading language models increasingly use sparse mixture-of-experts (MoE) architectures, which can shift the bottleneck from computation to memory, and expert pruning can relieve it at a potential cost to accuracy or generalization.
We introduce \methodname{}, a reconstruction-driven method for joint expert selection that accounts for native rerouting and gate renormalization.
For each layer, \methodname{} solves a convex relaxation of a streaming quadratic surrogate that is exact for single and paired deletions and needs only two additional expert evaluations per token, then refines the selection with greedy swaps under native rerouting.
The reconstruction objective supports functional token weighting, allowing each token's contribution to depend on its role in the response.
Guided by our empirical observations, we exploit this flexibility to balance reconstruction across reasoning and answer tokens and to emphasize reasoning-transition positions.
Under extreme pruning, \methodname{} outperforms the evaluated baselines in mean task retention without retraining.
\end{abstract}

\section{Introduction}
\label{sec:intro}

\begin{figure*}[t]
  \centering
  \includegraphics[width=\linewidth]{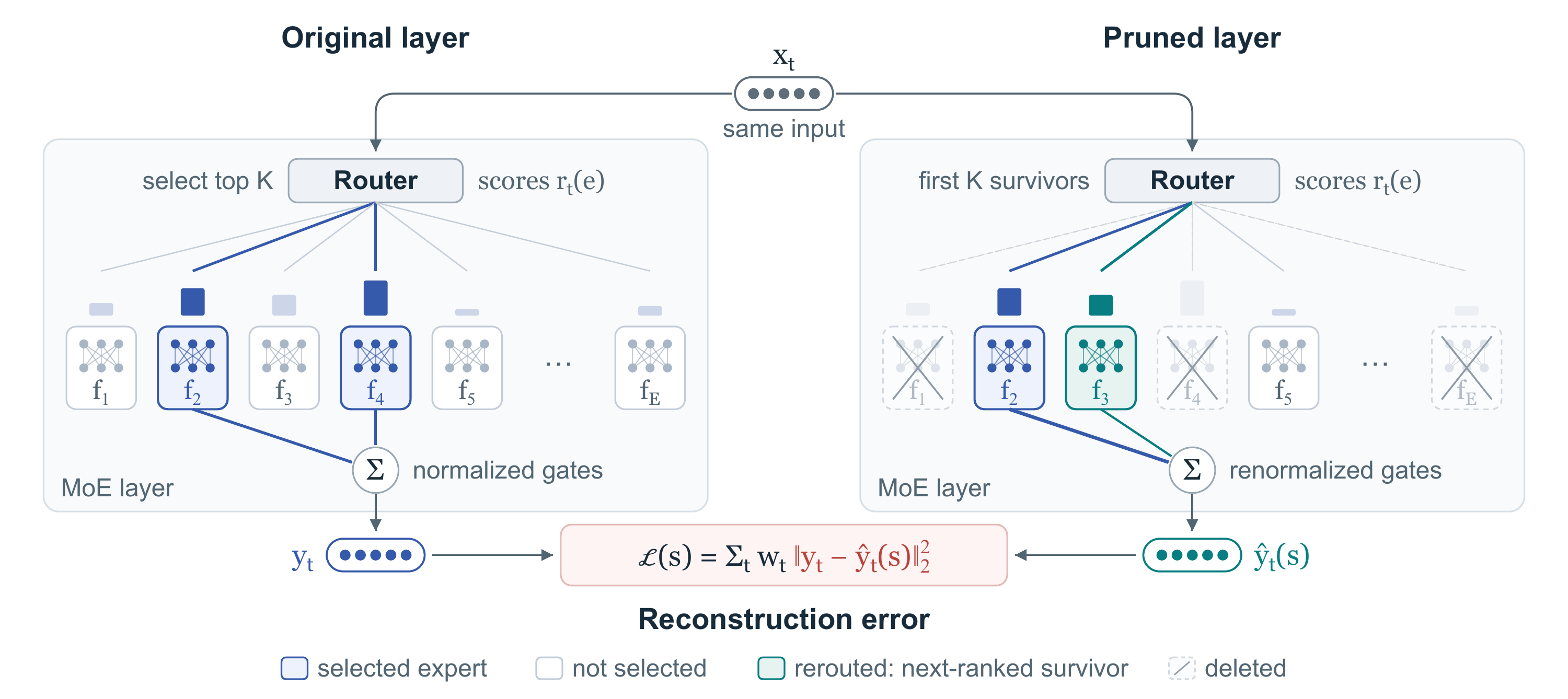}
  \caption{\textbf{The layerwise objective.}
  The same input $x_t$ enters the original MoE layer (left) and the pruned layer (right).
  The original layer's $K$ highest-ranked experts produce the routed output $y_t$. In the pruned
  layer, experts deleted by the survival mask $s$ cannot be selected, so the token runs its
  first $K$ surviving experts with renormalized gates, giving $\hat y_t(s)$.
  The loss $\mathcal L(s)$ sums the squared distance between the two outputs
  over all calibration tokens with weights $w_t$ (\cref{eq:objective}).}
  \label{fig:nqp-layer-objective}
\end{figure*}

Sparse mixture-of-experts (MoE) architectures have become an increasingly prominent approach to scaling language models. By activating only a small subset of expert networks for each token, they expand parameter capacity without a proportional increase in per-token computation~\citep{shazeer2017outrageously,fedus2022switch,deepseekv3,qwen3,glm5,inkling2small}. This separation changes the deployment bottleneck: reducing active computation does not eliminate the cost of storing the full expert pool or moving the weights and activations required for execution. Memory capacity, memory bandwidth, and, in distributed deployments, communication consequently become central constraints~\citep{rajbhandari2022deepspeedmoe}. The shift is especially consequential for serving workloads with limited weight reuse, where a model with relatively few active parameters can still require substantial hardware resources.

Pruning offers a direct way to reduce this footprint, by removing either individual weights~\citep{lecun1990optimal,hassibi1993second,han2015learning,frantar2023sparsegpt,sun2024wanda} or larger structured units~\citep{ma2023llmpruner,ashkboos2024slicegpt}. In MoE models, the natural unit is the expert: removing complete experts reduces the stored parameter count while preserving the internal structure of the surviving networks~\citep{lu2024notallexperts}. At a fixed number of active experts per token, this primarily reduces model capacity and memory requirements; latency and bandwidth benefits depend on the resulting routing, batching, and placement of experts. Reducing the expert-weight footprint could broaden on-premises deployment of specialized language models, particularly when sensitive inputs must remain within an organization's infrastructure.

REAP~\citep{lasby2025reap} ranks experts by their router-weighted output norms, RAZOR~\citep{razor2026} scores the effect of a single deletion, and HOPE~\citep{tseng2026hope} optimizes a quadratic bound on the error from pruning a set of experts.
These methods use proxies for layer reconstruction error after pruning and rerouting.
Most prior studies focus on removing up to half of the routed experts. At more aggressive
pruning levels, an expert that compensates for one deletion may itself be removed.
Each replacement can also change the gate weights of the other active experts.
We therefore introduce \methodname{}, \textbf{\methodfullname{}}, a method for jointly selecting the surviving experts
to minimize layer reconstruction error under the routing decisions induced by the entire set.

For each layer, \methodname{} optimizes a single survival mask shared across all tokens.
\methodname{} preserves the model's native routing rule. For each token, the router
skips pruned experts in its original ranking, selects the first $K$ survivors,
and normalizes their gates as usual.
We observe that the first $K+2$ experts in each token's ranking suffice to evaluate
the exact reconstruction losses of all single and paired deletions. We exploit this
property to construct a quadratic surrogate in a single pass over the calibration
tokens. Its convex relaxation provides an initial
mask after rounding. We then refine the mask by scoring each candidate
swap directly under top-$K$ rerouting and gate renormalization. Calibrating each
layer on inputs from the unpruned model lets us reuse a single replay across expert budgets.
In comparisons with our main baselines, \methodname{} achieves the lowest mean
reconstruction error across all evaluated models and expert budgets.

The explicit reconstruction objective of \methodname{} provides an additional degree
of freedom through the choice of token weights, independently of the optimization
procedure. Our experiments suggest that tokens differ in their importance for
downstream task retention. We therefore explore \emph{functional token weighting},
allowing each token's contribution to the reconstruction loss to depend on its role
in the response.

In reasoning models~\citep{guo2025deepseekr1}, long reasoning traces
dominate a uniform token average, leaving little weight for final answers and the positions
that predict the end of reasoning. Failure to make this transition can leave a response
without a final answer~\citep{nguyen2026reasonnotstop}. Our weighting scheme
reserves a small share of the reconstruction loss for transition
positions and divides the remaining weight equally between reasoning and answer tokens.
We find that this choice improves task retention under extreme pruning.

We make three contributions.
\begin{enumerate}[wide]
  \item \textbf{Extreme expert pruning.}
  Without retraining, \methodname{} outperforms the evaluated baselines in mean task
  retention under extreme expert pruning.

  \item \textbf{Scalable joint reconstruction.}
  We derive a streaming quadratic surrogate that captures exact pairwise deletion interactions
  and combine it with discrete swap refinement under native rerouting and gate renormalization.

  \item \textbf{Functional token weighting.}
  \methodname{} allows reconstruction errors to be weighted according to the functional
  role of each token. We empirically demonstrate that balancing reasoning and answer
  reconstruction while emphasizing reasoning transitions improves task retention
  under extreme pruning.
\end{enumerate}

\section{Related work}
\label{sec:related}

\paragraph{Reconstruction-based pruning.}
One-shot pruning methods use a small calibration set to estimate which weights a model can lose. Some measure how closely a pruned layer reproduces its original output~\citep{frantar2022obc}, while Wanda scores each weight using its magnitude and the norm of its input activations~\citep{sun2024wanda}. Structured pruning extends the choice to heads, channels, or even whole layers~\citep{men2024shortgpt}. Choosing which weights or units to keep under a fixed budget is a subset selection problem~\citep{benbaki2023chita,meng2024alps,meng2024osscar}, with a long history of continuous relaxations~\citep{joshi2009sensor} and local search by swaps~\citep{teitz1968heuristic,hazimeh2020fast}. In a sparse MoE layer, removing an expert also changes the computation for every token that selected it. The router picks a replacement and renormalizes the gates, so the cost of removing an expert depends on which other experts remain available.

\paragraph{Scoring experts independently.}
A common approach ranks experts by how often the router selects them~\citep{muzio2024seermoe}, by their activation norms~\citep{jaiswal2025fantastic}, or by their token-weighted output norms~\citep{dong2025easyep}. Other scores start from the change in layer output when one expert is removed. REAP~\citep{lasby2025reap} uses the router-weighted output norm, the term in its error bound that depends only on the removed expert. \citet{liu2026man} derive the exact change and recommend activation-based proxies that omit rerouting. RAZOR~\citep{razor2026} computes the change with rerouting and gate renormalization. An expert can therefore look cheap to remove because another expert is a good substitute. Removing both forces the router to choose a different replacement. Even when the replacements are distinct, the resulting changes in layer output can reinforce or cancel.

\paragraph{Joint selection.}
One way to capture these interactions is to run the pruned layer for each candidate set of experts, as NAEE~\citep{lu2024notallexperts} does. This identifies the set with the lowest reconstruction error under rerouting, but exhaustive search becomes impractical as the expert pool grows. Evolutionary search explores promising subsets while limiting the number of candidates evaluated~\citep{liu2024eep,yang2024moei2}. Shapley-based methods estimate how much an expert contributes across different coalitions~\citep{huang2025shapleymoe,zhang2026shape}.

Methods that approximate the cost of a subset differ in how they handle routing. SCHUR-A$^*$~\citep{chen2026schura} keeps the original routing fixed and certifies the best subset for a least-squares refit of the gate-weighted outputs. DS-MoE~\citep{lin2026dsmoe} also holds the gates fixed, using a second-order approximation to the loss before fine-tuning the pruned model. HOPE~\citep{tseng2026hope} bounds the contribution of replacement experts and omits gate renormalization. Its quadratic objective uses products of gate-weighted output norms, which discard the directions that determine whether two deletion effects reinforce or cancel.

Concurrent work on layer reconstruction includes OMP-MoE~\citep{li2026ompmoe} and OptEP~\citep{markovicvoronov2026optep}.
OMP-MoE greedily minimizes reconstruction error using fixed expert contributions recorded under the unpruned router.
OptEP optimizes a continuous relaxation of rerouted reconstruction by rescaling router scores before rounding and optionally refitting the retained weights.

\paragraph{Merging and complementary compression.}
Merging methods combine experts instead of deleting them~\citep{li2024mcsmoe,chen2024hcsmoe,zhou2025dern,jha2026ream,huang2026prime}; REAP argues that merging removes the router's independent control over the merged experts. Complementary techniques allocate non-uniform budgets across layers~\citep{bai2025diep,liu2026evoesap,zhang2026grape}, recalibrate the router~\citep{hyeon2026routerkd}, quantize or decompose experts~\citep{frantar2024qmoe,huang2025mcmoe,gu2025d2moe}, prune within experts~\citep{xie2024moepruner,li2026heapr}, or offload inactive experts to host memory~\citep{eliseev2023offloading,cao2025moelightning}, and can be combined with expert removal~\citep{he2025holistic}.

\paragraph{Calibration and reasoning models.}
One-shot compression is sensitive to calibration data, increasingly so at high sparsity, and self-generated text is an effective substitute for curated corpora~\citep{williams2024calibration,ji2025beware,williams2025selfcalibration}. Calibrating reasoning models on their own chains of thought improves pruned accuracy~\citep{lucas2026rac,xiang2026thinkbeforeprune}, and calibrating on a target domain changes which experts survive and can yield compact specialists~\citep{pei2026premoe,martin2026translation}. Reconstruction objectives can also weight tokens by attention-derived importance~\citep{sung2026rsq} or, in OptEP, by inverse expert frequency~\citep{markovicvoronov2026optep}. Perplexity can hide capability loss under compression~\citep{jaiswal2024compressing}, and reasoning models add failure modes of their own. \citet{lucas2026rac} report that pruning can lengthen the chain of thought. The end of reasoning is also a known control point for test-time compute~\citep{muennighoff2025s1,yang2026deer}. \citet{nguyen2026reasonnotstop} attribute much of the accuracy loss of weight-pruned reasoning models to a failure to stop during generation, which they mitigate by activation steering at inference. Under teacher forcing, the same models still predict the end-of-thinking token where the dense model stops.

\section{Method}
\label{sec:method}

\begin{figure*}[t]
  \centering
  \includegraphics[width=\linewidth]{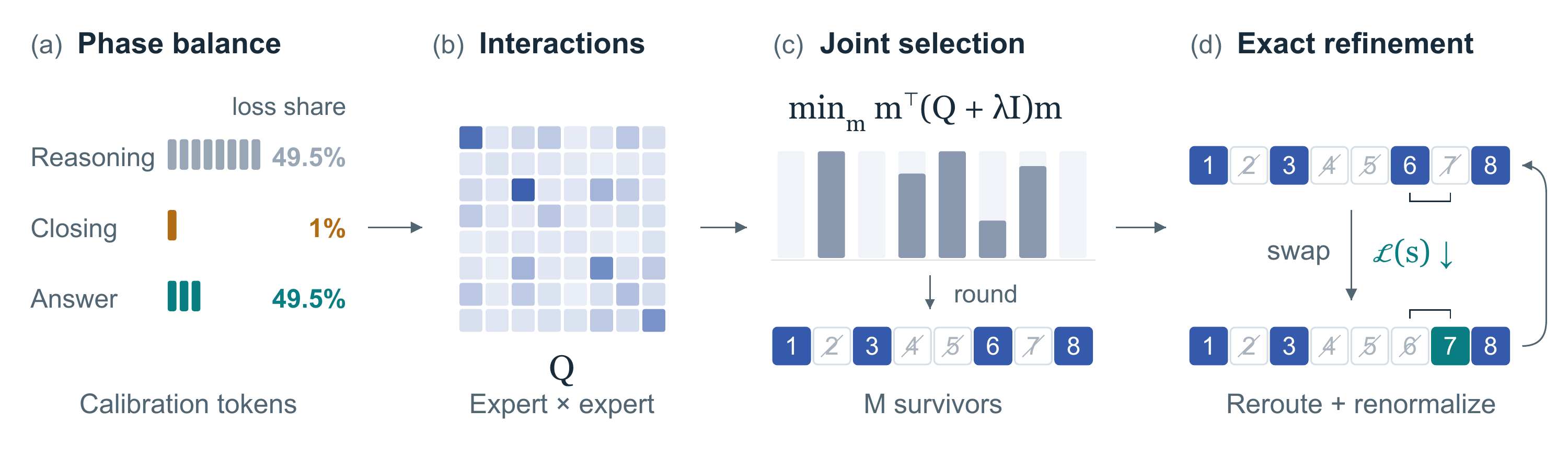}
  \caption{\methodname{} overview.
  \methodname{} retains $M$ of $E$ routed experts per layer, using one mask shared across tokens.
  \textbf{(a)} Phase weights balance reasoning and answer reconstruction while reserving a share
  for positions that predict the model's reasoning-to-answer transition.
  \textbf{(b)} Exact losses for individual and paired deletions determine the matrix $Q$.
  \textbf{(c)} We minimize $m^\top(Q+\lambda I)m$ over $m\in[0,1]^E$ with
  $\mathbf 1^\top m=E-M$ and delete the $E-M$ experts with the largest $m_e$.
  \textbf{(d)} One-for-one swaps then reduce the exact loss $\mathcal L(s)$,
  recomputing expert rerouting and renormalization, until no single swap improves it.
  Filled tiles survive; crossed tiles are deleted.}
  \label{fig:nqp-overview}
\end{figure*}

\begin{figure*}[t]
  \centering
  \includegraphics[width=\linewidth]{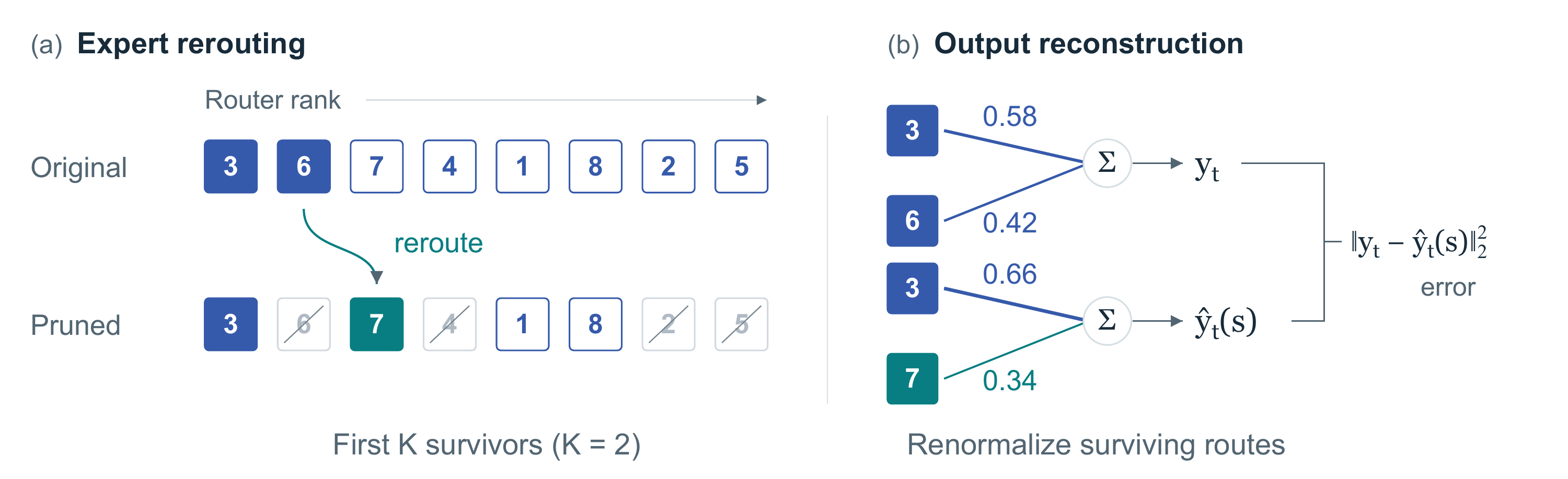}
  \caption{\textbf{Close-up: routing-aware reconstruction}
  ($E=8$, $M=4$, $K=2$).
  \textbf{(a)} Pruning preserves this token's router ranking and selects its first $K$
  surviving experts: with survivors $\{1,3,7,8\}$, expert 7 replaces deleted expert 6.
  \textbf{(b)} Scores are normalized over the selected set, so rerouting changes both the
  participating experts and their coefficients, including the weight of unchanged expert 3.}
  \label{fig:nqp-routing-detail}
\end{figure*}

In each MoE layer, we want to keep $M$ of the $E$ routed experts so
that the pruned layer's outputs stay as close as possible to the original ones
(\cref{fig:nqp-layer-objective}). Because tokens from deleted experts are rerouted to
lower-ranked survivors (\cref{fig:nqp-routing-detail}), the effect of dropping an expert depends on
which other experts survive. \methodname{} chooses the surviving set jointly in two stages
(\cref{fig:nqp-overview}): a fast quadratic program first picks an initial mask that accounts for
pairwise interactions, and greedy one-for-one swaps then refine it directly on the exact
pruned-layer error. We weight tokens by phase to balance long reasoning traces
with shorter final answers and reasoning-transition positions.

\noindent\textbf{Pruning objective.} For token $t$ with layer input $x_t$, the router assigns each
of the $E$ routed experts a positive gate score $p_t(e)$ (e.g., via softmax or sigmoid) and a
ranking score $r_t(e)$, which may differ from $p_t(e)$ by a selection-only bias, as in DeepSeek-V3.
Let $\pi_t$ be the permutation of expert IDs in descending order of $r_t(e)$, with ties broken
deterministically, so $\pi_t(i)$ is the expert at rank $i$.
Let $s\in\{0,1\}^E$ be the layer's pruning mask, shared across tokens, where $s_e=1$ if expert $e$
is kept and $0$ if pruned, with $\mathbf1^\top s=M$. Provided $M\ge K$, let $\mathcal A_t(s)\subseteq\{1,\dots,E\}$ denote the $K$ experts activated
for token $t$ under mask $s$, i.e., the first $K$ kept experts in $\pi_t$. Normalizing the gate scores
over $\mathcal A_t(s)$ gives the routed output
\begin{equation}
  \hat y_t(s)
  =\frac{\sum_{e\in\mathcal A_t(s)}p_t(e)\,f_e(x_t)}{\sum_{j\in\mathcal A_t(s)}p_t(j)},
\end{equation}
where $f_e(x_t)$ is the output of expert $e$ and $y_t:=\hat y_t(\mathbf1)$ is the unpruned
routed output. For fixed $x_t$, contributions from shared experts~\citep{dai2024deepseekmoe}
and residual connections cancel in $y_t-\hat y_t(s)$, so we omit them from both outputs.
We preserve native routing and normalization, excluding only pruned experts from selection.
We fit $s$ on a set $\mathcal T$ of $N$ calibration tokens using fixed inputs from teacher-forced
replay of the unpruned model by solving
\begin{equation}
  \begin{aligned}
    &\min_{s\in\{0,1\}^E}\;\mathcal L(s)
     :=\sum_{t\in\mathcal T}w_t\left\|y_t-\hat y_t(s)\right\|_2^2 \\
    &\text{s.t.}\quad \mathbf1^\top s=M,
  \end{aligned}
  \label{eq:objective}
\end{equation}
where $w_t\ge 0$ are token weights with $\sum_{t\in\mathcal T}w_t=1$.

\noindent\textbf{Functional token weighting.} Reasoning traces and final answers vary
in length across models. Both matter for task performance, yet a uniform token average gives
more weight to the longer phase and almost none to the rare positions that predict the
transition from reasoning to answering. In our experiments, we partition $\mathcal T$ into reasoning,
answer, and closing tokens (the transition token itself starts the answer phase) and set $w_t$
so that the loss weights their per-phase mean squared errors as
\begin{equation}
 \mathcal L(s)=\tfrac{1-\alpha}{2}
 \bigl(\mathcal L_{\mathrm{think}}(s)+\mathcal L_{\mathrm{ans}}(s)\bigr)
 +\alpha\,\mathcal L_{\mathrm{close}}(s),
 \label{eq:closing-loss}
\end{equation}
where each token's weight $w_t$ equals its phase share divided by the number of tokens in that
phase.

\noindent\textbf{Gram-matrix loss reformulation.} To score many candidate masks cheaply without
operating on high-dimensional expert outputs, we rewrite $\mathcal L(s)$ using per-token Gram
matrices.
Let $z_t(s)\in\{0,1\}^E$ be the binary indicator of $\mathcal A_t(s)$ ordered by router rank, so
$z_{t,i}(s)=\mathbf1\{\pi_t(i)\in\mathcal A_t(s)\}$.
Define the gate normalizer $Z_t(s):=\sum_{e\in\mathcal A_t(s)}p_t(e)$ and the centered weighted
residual $a_{t,i}:=p_t(\pi_t(i))\bigl(f_{\pi_t(i)}(x_t)-y_t\bigr)$. Then
\begin{equation}
 \hat y_t(s)-y_t
 =\frac{1}{Z_t(s)}\sum_{i=1}^E z_{t,i}(s)\,a_{t,i}.
 \label{eq:normalized-output}
\end{equation}
Forming the per-token Gram matrix $G_{t,ij}=a_{t,i}^\top a_{t,j}$ and substituting into
\cref{eq:objective} gives
\begin{equation}
 \mathcal L(s)=\sum_{t\in\mathcal T}w_t
 \frac{z_t(s)^\top G_t z_t(s)}{Z_t(s)^2}.
 \label{eq:exact-native}
\end{equation}

\noindent\textbf{Stage~1: Quadratic initialization.} Evaluating \cref{eq:exact-native}
for all $\binom{E}{M}$ masks is prohibitively expensive when $E$ is in the hundreds.
We construct a quadratic surrogate that matches the exact loss whenever at most
two experts are deleted.

Let $m:=\mathbf1-s\in\{0,1\}^E$ be the deletion mask and $\mathbf u_e$ the unit vector
corresponding to expert $e$. For $E\ge K+2$ and distinct experts $e$ and $f$, define
\begin{equation}
 \begin{aligned}
  L_e&:=\mathcal L(\mathbf1-\mathbf u_e),\\
  L_{ef}&:=\mathcal L(\mathbf1-\mathbf u_e-\mathbf u_f).
 \end{aligned}
 \label{eq:deletion-costs}
\end{equation}
Both losses include rerouting and gate renormalization. We set
$\mathcal L^{\mathrm{sur}}(m):=m^\top Qm$ with symmetric matrix
\begin{equation}
 Q_{ef}=
 \begin{cases}
 L_e, & e=f,\\
 \tfrac12(L_{ef}-L_e-L_f), & e\ne f.
 \end{cases}
 \label{eq:surrogate}
\end{equation}

Constructing this block requires only two additional expert evaluations per token
and $O(K^2d)$ arithmetic operations for expert output dimension $d$.
We stream the weighted contributions into $Q$.

We apply the smallest nonnegative spectral shift $\lambda$ that makes
$Q+\lambda I$ positive semidefinite. We then solve the convex relaxation
\begin{equation}
 \min_{m\in[0,1]^E}\;m^\top(Q+\lambda I)m
 \quad\text{s.t.}\quad \mathbf1^\top m=E-M.
 \label{eq:relaxed-program}
\end{equation}
The spectral shift preserves the optimal solutions of the binary quadratic surrogate.
We use OSQP~\citep{stellato2020osqp} as the primary solver and fall back to
Clarabel~\citep{goulart2024clarabel} if OSQP fails. We then delete the $E-M$
experts with the largest relaxed values.

\noindent\textbf{Stage~2: Swap refinement.} Starting from the rounded Stage~1 solution,
we refine the survival mask on a sampled subset of calibration tokens that includes all
reasoning-transition positions. Each iteration evaluates all $M(E-M)$ one-for-one swaps
under the exact reconstruction objective (\cref{eq:exact-native}).

For each surviving expert $a$ and deleted expert $b$, the candidate mask $s'=s-\mathbf u_a+\mathbf u_b$ keeps $M$ experts.
We recompute the rerouted expert sets and gate normalizers in \cref{eq:exact-native} to score each swap,
\begin{equation}
 \Delta_{a,b}=\mathcal L(s')-\mathcal L(s).
 \label{eq:native-swap}
\end{equation}
We greedily apply the swap that minimizes $\Delta_{a,b}$ until no swap reduces the loss
by more than a tolerance $\varepsilon$, yielding an $\varepsilon$-approximate one-swap
local minimum on the search set. To score swaps, we cache the Gram matrix for a prefix of each token's router
ranking and extend it when rerouting reaches a deeper expert.

\section{Experimental setup}
\label{sec:setup}

\noindent\textbf{Models.} We calibrate and benchmark the four mixture-of-experts models in
\cref{tab:setup-models}. Our main baselines are REAP, RAZOR, and HOPE.
We also reproduced OptEP and OMP-MoE (\cref{tab:main}) because neither method had publicly available code.
We omit OptEPs optional expert-weight update as the published procedure does not specify how to preserve FP4 or FP8 expert weights during refitting.
For OMP-MoE, we retain the same number of experts in every layer to match the per-layer budget across methods.

\begin{table}[t]
\centering
\caption{Expert counts per unpruned MoE layer. The router selects $K$ of its $E$ routed
experts for each token.}
\label{tab:setup-models}
\small
\begin{tabular}{@{}lrr@{}}
\toprule
Model & Routed ($E$) & Per token ($K$) \\
\midrule
Qwen3.8-Flash-Next & 512 & 10 \\
GLM-5.3-Flash      & 288 &  8 \\
DeepSeek-V4.1-Flash & 384 & 6 \\
Inkling-2-Small    & 384 &  8 \\
\bottomrule
\end{tabular}
\end{table}

\begin{table}[!ht]
\centering
\caption{Evaluation benchmarks. For SuperGPQA, we use a subset stratified
proportionally by discipline (Appendix~\ref{app:supergpqa-sampling}).}
\label{tab:setup-benchmarks}
\small
\setlength{\tabcolsep}{3pt}
\begin{tabular}{@{}llrr@{}}
\toprule
Benchmark & Field & \shortstack[r]{Problems\\$\times$ draws} & Total \\
\midrule
MATH-500         & Math reasoning        & $500\times 2$     & 1,000 \\
AIME'26          & Math reasoning        & $30\times 8$      & 240 \\
LiveCodeBench v6 & Coding                & $175\times 4$     & 700 \\
HumanEval+       & Coding                & $164\times 1$     & 164 \\
IFEval           & Instruction following & $541\times 1$     & 541 \\
IFBench          & Instruction following & $300\times 1$     & 300 \\
SuperGPQA        & Graduate knowledge    & $2{,}000\times 1$ & 2,000 \\
\bottomrule
\end{tabular}
\end{table}

\begin{figure*}[!t]
\centering
\begin{tikzpicture}
\newcommand{\plotMeanCI}[3]{%
  \addplot[mark=none,#3,error bars/.cd,y dir=both,y explicit,
    error bar style={solid,line width=0.95pt},error mark=-,
    error mark options={rotate=90,mark size=3pt,solid,line width=0.95pt}]
    table[x expr={\fpeval{100*(#1-\thisrow{keep})/#1}},y=#2,
      y error minus expr={\thisrow{#2}-\thisrow{#2Lo}},
      y error plus expr={\thisrow{#2Hi}-\thisrow{#2}}] {\normalizeddata};%
}
\newcommand{\plotNormalizedMean}[2]{%
  \pgfplotstableread[row sep=\\]{keep purge purgeLo purgeHi razor razorLo razorHi
    reap reapLo reapHi hope hopeLo hopeHi\\#2}\normalizeddata
  \plotMeanCI{#1}{purge}{color=blue!75!black,solid,thick}
  \plotMeanCI{#1}{razor}{color=red!75!black,dashed,thick}
  \plotMeanCI{#1}{reap}{color=green!50!black,densely dotted,thick}
  \plotMeanCI{#1}{hope}{color=orange!85!black,dashdotted,thick}
}
\begin{groupplot}[
  group style={group size=4 by 1,horizontal sep=0.86cm,
    yticklabels at=edge left},
  width=0.185\linewidth,height=0.105\textheight,scale only axis=true,
  xlabel={Pruned experts (\%)},
  xmin=50,xtick distance=12.5,clip=false,
  ymin=-3,ymax=103,ytick={0,25,50,75,100},
  ymajorgrids,grid style={gray!25},
  title style={font=\footnotesize},label style={font=\scriptsize},tick label style={font=\scriptsize},
  legend style={font=\scriptsize,draw=none},legend columns=4
]
\nextgroupplot[title={Qwen3.8-Flash-Next},xmax=87.5,ylabel={Normalized mean (\%)},
  legend to name=normalizedMeanLegend,legend entries={\methodname{},RAZOR,REAP,HOPE}]
\plotNormalizedMean{512}{
  256  94.7 92.8 96.5   95.9 94.1 97.6   95.1 93.2 96.7   94.8 92.9 96.5\\
  160  88.4 86.6 90.2   87.7 85.9 89.5   76.7 74.5 78.9   60.2 58.0 62.4\\
  128  80.8 78.9 82.7   70.6 68.3 72.6   70.5 68.3 72.6   30.4 28.2 32.6\\
   96  64.1 61.7 66.4   33.3 31.1 35.6   21.2 19.2 23.3   7.2 6.2 8.3\\
   64  8.8 7.6 10.2   1.5 1.1 2.0   3.0 2.4 3.7   0.9 0.5 1.2\\
}
\nextgroupplot[title={GLM-5.3-Flash},xmin=25,xmax=75]
\plotNormalizedMean{288}{
  216  98.0 95.4 100.4   95.3 92.7 97.8   94.3 91.5 96.8   95.4 92.7 97.9\\
  180  89.8 86.9 92.5   86.3 83.2 88.9   86.0 83.2 88.6   82.0 78.9 84.8\\
  144  83.5 80.7 86.2   71.4 68.8 74.2   74.1 71.1 76.9   64.8 61.8 67.6\\
  128  78.8 76.2 81.5   65.7 62.9 68.5   64.3 61.5 67.0   59.8 56.9 62.4\\
   96  48.7 46.1 51.4   39.9 37.3 42.4   43.2 40.5 45.8   38.6 36.1 41.2\\
   72  19.9 18.2 21.8   10.7 9.5 11.8   17.8 16.2 19.4   8.8 7.7 9.9\\
}
\nextgroupplot[title={DeepSeek-V4.1-Flash},xmax=87.5]
\plotNormalizedMean{384}{
  192  95.9 94.0 97.5   97.0 95.4 98.5   97.2 95.5 98.7   95.9 94.2 97.5\\
  128  89.8 87.8 91.6   90.6 88.7 92.4   88.0 86.0 89.9   89.2 87.4 91.0\\
   96  82.7 80.5 84.7   70.0 67.5 72.5   66.9 64.5 69.1   58.2 56.1 60.3\\
   80  77.4 75.1 79.5   30.3 27.9 32.6   44.9 42.1 47.5   48.1 46.1 50.3\\
   64  62.6 60.3 65.0   11.2 10.0 12.6   12.0 10.6 13.5   30.7 28.4 33.1\\
}
\nextgroupplot[title={Inkling-2-Small},xmax=87.5]
\plotNormalizedMean{384}{
  192  96.0 94.3 97.6   92.3 90.4 94.1   91.6 89.7 93.4   87.3 84.9 89.5\\
  128  90.1 88.2 91.9   56.0 53.1 58.9   59.8 56.9 62.6   56.7 54.1 59.0\\
   96  79.7 77.5 81.7   25.2 23.5 27.1   24.2 22.5 26.0   27.7 25.9 29.6\\
   64  49.6 46.7 52.4   9.3 8.3 10.4   7.7 6.7 8.7   1.5 1.0 2.0\\
   48  24.9 22.9 27.1   9.6 8.5 10.7   8.8 7.8 9.9   4.0 3.3 4.8\\
}
\end{groupplot}
\end{tikzpicture}\par
\smallskip
\pgfplotslegendfromname{normalizedMeanLegend}\par
\caption{Normalized mean accuracy across seven benchmarks versus the percentage of routed experts pruned per layer.
Error bars show reported 95\% bootstrap intervals.}
\label{fig:normalized-mean}
\end{figure*}
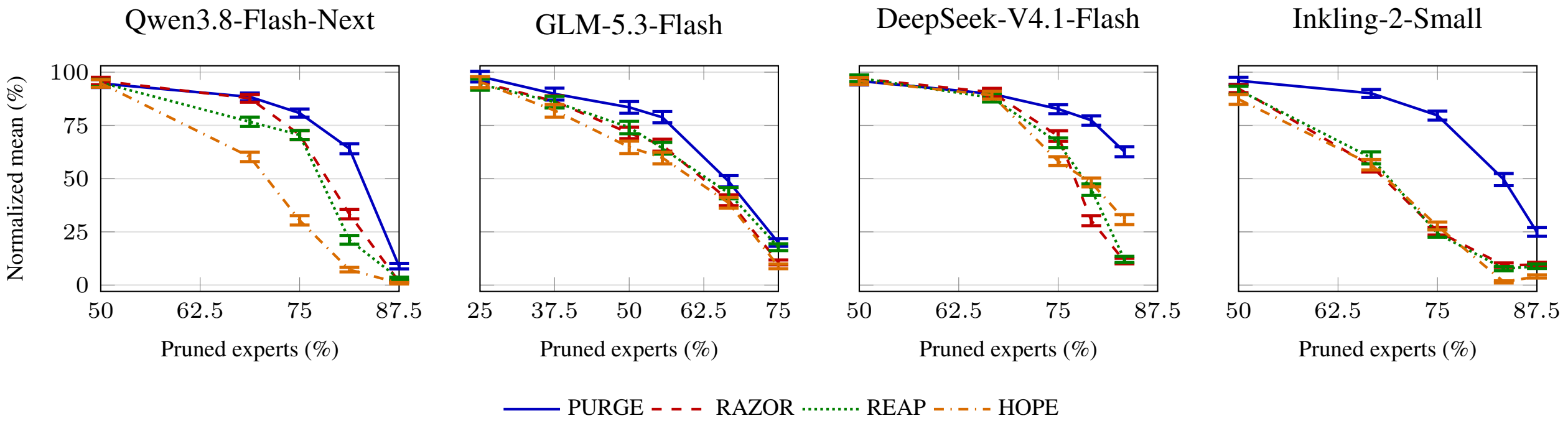

\begin{table*}[!t]
\centering
\caption{Accuracy (\%) at 75\% pruning, or 50\% for GLM-5.3-Flash due to its earlier decline (\cref{fig:normalized-mean}). All pruned methods share the per-layer expert count shown for \methodname{}. We normalize by each task's unpruned score before averaging. $\pm$ denotes 95\% interval half-widths (\cref{app:additional-results}).}
\label{tab:main}
  \fontsize{9pt}{10pt}\selectfont
  \renewcommand{\scoreerror}[1]{\,\(\pm\)#tables/nqp_main.tex}%
  \renewcommand{\arraystretch}{0.85}%
  \setlength{\tabcolsep}{2.8pt}%
  \begin{tabular}{@{}>{\cellcolor{white}}l>{\cellcolor{white}}rl*{8}{r}@{}}
  \toprule
  Model & Kept & \makebox[7em][l]{Method} & MATH-500 & AIME'26 & LCB v6 & HumanEval+ & IFEval & IFBench & SuperGPQA & \shortstack[r]{Normalized\\mean} \\
  \midrule
   & 512 & Unpruned & 99.1 & 94.2 & 79.4 & 95.1 & 91.1 & 83.7 & 69.8 & 100.0 \\
\addlinespace[1pt]
\rowcolor{purgeRow} & 128 & \methodname{} & \textbf{97.8} & \textbf{95.4} & 65.6 & 91.5 & 64.5 & 59.3 & 31.6 & \textbf{80.8}\scoreerror{1.9} \\
\rowcolor{highPruning} &  & Stage~1 & 97.3 & 95.0 & \textbf{72.7} & 91.5 & 49.4 & 49.7 & 30.9 & 77.8\scoreerror{1.9} \\
\rowcolor{highPruning} &  & \methodname{}~$\alpha=0$ & 96.4 & 91.7 & 66.4 & 87.2 & 48.8 & 42.7 & 29.1 & 73.7\scoreerror{2.0} \\
\rowcolor{highPruning} &  & \methodname{}~Uniform & 77.9 & 86.7 & 22.0 & 36.6 & 43.1 & 48.7 & \textbf{32.6} & 55.6\scoreerror{2.1} \\
 &  & OptEP & 78.2 & 44.6 & 41.9 & \textbf{92.7} & \textbf{70.6} & \textbf{61.7} & 18.5 & 64.9\scoreerror{2.9} \\
 &  & OMP-MoE & 61.1 & 73.8 & 10.9 & 23.2 & 23.3 & 25.3 & 21.7 & 37.9\scoreerror{2.1} \\
 &  & RAZOR & 94.1 & 89.2 & 67.1 & 76.8 & 48.4 & 42.3 & 24.6 & 70.6\scoreerror{2.1} \\
 &  & REAP & 93.3 & 93.3 & 64.1 & 70.1 & 50.5 & 48.3 & 22.9 & 70.5\scoreerror{2.1} \\
\multirow{-10}{*}{\shortstack[l]{Qwen\\3.8-Flash-Next}} &  & HOPE & 61.2 & 40.8 & 15.0 & 32.3 & 18.7 & 16.0 & 10.6 & 30.4\scoreerror{2.2} \\
\midrule
 & 384 & Unpruned & 97.3 & 97.5 & 88.0 & 95.1 & 96.1 & 77.7 & 70.9 & 100.0 \\
\addlinespace[1pt]
\rowcolor{purgeRow} & 96 & \methodname{} & 96.4 & 93.8 & \textbf{70.3} & 79.9 & 70.1 & \textbf{66.7} & 43.1 & \textbf{82.7}\scoreerror{2.1} \\
\rowcolor{highPruning} &  & Stage~1 & 96.1 & 92.1 & 62.4 & 81.7 & \textbf{70.4} & 63.7 & 43.0 & 80.8\scoreerror{2.1} \\
\rowcolor{highPruning} &  & \methodname{}~$\alpha=0$ & \textbf{96.9} & 91.7 & 67.7 & \textbf{84.1} & 67.7 & 66.0 & 42.8 & 82.1\scoreerror{2.1} \\
\rowcolor{highPruning} &  & \methodname{}~Uniform & 92.8 & \textbf{94.6} & 37.1 & 69.5 & 30.3 & 32.3 & 42.6 & 63.0\scoreerror{2.0} \\
 &  & OptEP & 93.4 & 81.2 & 33.1 & 70.7 & 68.6 & 57.3 & \textbf{45.6} & 71.6\scoreerror{2.5} \\
 &  & OMP-MoE & 94.5 & \textbf{94.6} & 41.7 & 72.0 & 34.8 & 39.7 & 45.2 & 66.9\scoreerror{2.0} \\
 &  & RAZOR & 96.2 & 85.4 & 58.1 & 79.9 & 52.7 & 41.0 & 32.8 & 70.0\scoreerror{2.5} \\
 &  & REAP & 92.8 & 84.2 & 55.3 & 79.3 & 43.6 & 42.7 & 28.4 & 66.9\scoreerror{2.3} \\
\multirow{-10}{*}{\shortstack[l]{DeepSeek\\V4.1-Flash}} &  & HOPE & 85.3 & 78.3 & 36.3 & 51.8 & 30.5 & 39.3 & 43.7 & 58.2\scoreerror{2.1} \\
\midrule
 & 384 & Unpruned & 98.6 & 95.8 & 84.4 & 95.1 & 93.2 & 77.7 & 69.7 & 100.0 \\
\addlinespace[1pt]
\rowcolor{purgeRow} & 96 & \methodname{} & 97.6 & 89.2 & 54.7 & \textbf{91.5} & 70.2 & 56.0 & 39.8 & 79.7\scoreerror{2.1} \\
\rowcolor{highPruning} &  & Stage~1 & 97.1 & 90.8 & \textbf{57.6} & 90.2 & \textbf{72.1} & 55.7 & 38.6 & \textbf{80.1}\scoreerror{2.2} \\
\rowcolor{highPruning} &  & \methodname{}~$\alpha=0$ & \textbf{98.1} & 90.8 & 56.7 & 90.9 & 68.6 & 54.0 & 39.8 & 79.6\scoreerror{2.2} \\
\rowcolor{highPruning} &  & \methodname{}~Uniform & 97.2 & 90.8 & 16.1 & 64.6 & 68.0 & 49.3 & 40.0 & 67.8\scoreerror{2.1} \\
 &  & OptEP & 87.4 & 37.1 & 29.4 & 75.6 & 67.1 & 47.0 & 32.1 & 60.0\scoreerror{2.8} \\
 &  & OMP-MoE & 97.7 & \textbf{93.3} & 19.9 & 54.9 & 67.5 & \textbf{57.3} & \textbf{40.1} & 68.8\scoreerror{2.1} \\
 &  & RAZOR & 41.0 & 0.4 & 15.4 & 36.6 & 32.7 & 16.3 & 15.0 & 25.2\scoreerror{1.8} \\
 &  & REAP & 39.2 & 0.4 & 12.4 & 32.3 & 31.8 & 19.7 & 14.7 & 24.2\scoreerror{1.8} \\
\multirow{-10}{*}{\shortstack[l]{Inkling\\2-Small}} &  & HOPE & 26.1 & 0.8 & 6.9 & 29.9 & 51.6 & 34.7 & 19.1 & 27.7\scoreerror{1.8} \\
\midrule
 & 288 & Unpruned & 97.6 & 85.0 & 70.0 & 94.5 & 91.3 & 67.7 & 69.5 & 100.0 \\
\addlinespace[1pt]
\rowcolor{purgeRow} & 144 & \methodname{} & 97.4 & \textbf{83.8} & 62.0 & 92.7 & 57.5 & \textbf{50.0} & 43.6 & \textbf{83.5}\scoreerror{2.7} \\
\rowcolor{highPruning} &  & Stage~1 & 96.5 & 79.6 & 61.7 & \textbf{95.1} & \textbf{59.9} & 45.0 & 43.9 & 82.4\scoreerror{2.8} \\
\rowcolor{highPruning} &  & \methodname{}~$\alpha=0$ & 97.4 & 80.8 & \textbf{62.6} & 90.9 & 57.7 & 45.7 & 40.4 & 81.3\scoreerror{2.8} \\
\rowcolor{highPruning} &  & \methodname{}~Uniform & 97.9 & \textbf{83.8} & 60.9 & \textbf{95.1} & 58.4 & 47.7 & 43.4 & 83.3\scoreerror{2.5} \\
 &  & OptEP & 96.1 & 74.6 & 43.7 & 88.4 & 57.3 & 39.7 & \textbf{46.8} & 75.8\scoreerror{2.8} \\
 &  & OMP-MoE & \textbf{98.0} & 77.9 & 56.3 & 92.1 & 48.1 & 43.0 & 44.1 & 78.5\scoreerror{2.9} \\
 &  & RAZOR & 96.2 & 75.4 & 54.9 & 86.6 & 37.0 & 31.7 & 38.5 & 71.4\scoreerror{2.7} \\
 &  & REAP & 96.5 & 75.8 & 56.9 & 90.9 & 42.0 & 35.0 & 38.6 & 74.1\scoreerror{2.9} \\
\multirow{-10}{*}{\shortstack[l]{GLM\\5.3-Flash}} &  & HOPE & 95.3 & 65.8 & 41.3 & 89.0 & 33.5 & 27.7 & 33.1 & 64.8\scoreerror{2.9} \\
\bottomrule
\space
  \end{tabular}
\end{table*}

\begin{table*}[!t]
\centering
\caption{Held-out fidelity and normalized mean accuracy (\cref{tab:main}) at 75\% pruning.
Weighted columns use \cref{eq:closing-loss}. Bold marks the best scores among the variants shown for each model.}
\label{tab:fidelity}
\footnotesize
\renewcommand{\arraystretch}{0.89}
\setlength{\tabcolsep}{3pt}
\setlength{\aboverulesep}{1.5pt}
\setlength{\belowrulesep}{1.5pt}
\begin{tabular*}{\linewidth}{@{\extracolsep{\fill}}llrrrrr@{}}
\toprule
\multirow{2}{*}{Model} & \multirow{2}{*}{Variant}
 & \multicolumn{2}{c}{Reconstruction error $\downarrow$}
 & \multicolumn{2}{c}{KL divergence $\downarrow$}
 & Normalized \\
\cmidrule(lr){3-4}\cmidrule(lr){5-6}
 & & Uniform & Weighted & Uniform & Weighted & mean (\%) $\uparrow$ \\
\midrule
\multirow{3}{*}{Qwen3.8-Flash-Next} & Uniform & \textbf{0.2096} & 0.3497 & \textbf{0.0965} & 0.1493 & 55.6\scoreerror{2.1} \\
 & \methodname{} & 0.2378 & \textbf{0.3065} & 0.1185 & \textbf{0.1445} & \textbf{80.8}\scoreerror{1.9} \\
 & Stage~1 & 0.2400 & 0.3248 & 0.1183 & 0.1473 & 77.8\scoreerror{1.9} \\
\midrule
\multirow{3}{*}{DeepSeek-V4.1-Flash} & Uniform & \textbf{0.1477} & 0.2289 & \textbf{0.2522} & 0.2829 & 63.0\scoreerror{2.0} \\
 & \methodname{} & 0.1626 & \textbf{0.2005} & 0.2737 & 0.2600 & \textbf{82.7}\scoreerror{2.1} \\
 & Stage~1 & 0.1633 & 0.2026 & 0.2662 & \textbf{0.2529} & 80.8\scoreerror{2.1} \\
\midrule
\multirow{3}{*}{Inkling-2-Small} & Uniform & \textbf{0.1721} & 0.2629 & \textbf{0.1336} & 0.1883 & 67.8\scoreerror{2.1} \\
 & \methodname{} & 0.1879 & \textbf{0.2373} & 0.1448 & \textbf{0.1645} & 79.7\scoreerror{2.1} \\
 & Stage~1 & 0.1879 & 0.2379 & 0.1464 & 0.1679 & \textbf{80.1}\scoreerror{2.2} \\
\bottomrule
\end{tabular*}

\end{table*}

\noindent\textbf{Calibration.} RAZOR's calibration set, RazorCal, contains 2,048 chat sessions spanning seven domains.
Each unpruned model generates the final assistant turn,
conditioned on the preceding conversation. The methods share each model's
generated calibration set.
We use response tokens from 1,841 sessions for expert selection and reserve the
remaining 207 sessions for evaluation.

\noindent\textbf{Implementation.} For all methods, we mask pruned experts to avoid
reloading weights between runs. Each token routes to the top-$K$ unmasked experts
with the model's usual gate normalization and output scaling.
For deployment, we recommend removing pruned experts' weights from the checkpoint.
For Stage~2, we randomly subsample the calibration tokens at a rate of 1:50
to reduce the memory footprint.
We use a transition share of $\alpha=1\%$
for all-domain calibration.

\noindent\textbf{Evaluation.} The seven benchmarks in \cref{tab:setup-benchmarks} cover
mathematical reasoning~\citep{hendrycks2021math,lightman2024verify,dekoninck2026matharena},
coding~\citep{liu2023evalplus,jain2025livecodebench},
instruction following~\citep{zhou2023ifeval,pyatkin2025ifbench},
and graduate-level knowledge~\citep{supergpqa2025}.
All runs use the default reasoning mode and allow up to 65,536 generated tokens per response.

\Cref{fig:reconstruction-all} compares held-out reconstruction error across budgets using a normalized
version of \cref{eq:objective} with uniform token weights. At 75\% pruning, we also
measure mean layerwise relative squared error and next-token KL divergence
from the unpruned to the pruned model (\cref{tab:fidelity}).

\noindent\textbf{Ablations.} Stage~1 uses the functional token weights in
\cref{eq:closing-loss} and rounds the solution of \cref{eq:relaxed-program}
without swap refinement. Uniform runs both stages with equal weights on response tokens.

\begin{figure*}[!t]
\centering
\begin{tikzpicture}
\pgfplotstableread[row sep=\\]{
  keep all0 all1 all5 allUniform close0 close1 close5 closeUniform\\
   64 0.4693 0.4735 0.4846 0.442 1.071 0.590 0.218 1.422\\
   96 0.3256 0.3285 0.3344 0.305 0.770 0.336 0.148 1.174\\
  128 0.2362 0.2378 0.2426 0.219 0.569 0.250 0.109 0.973\\
  160 0.1746 0.1759 0.1791 0.161 0.425 0.173 0.076 0.737\\
  256 0.0742 0.0748 0.0759 0.068 0.189 0.072 0.024 0.352\\
}\transitionerrors
\pgfplotsset{
  uniformWeight/.style={color=teal!75!black,mark=diamond*,mark size=2pt,dashdotted,thick},
  alphaZero/.style={color=gray!75!black,mark=square,mark size=2.1pt,dashed,thick},
  alphaOne/.style={color=blue!75!black,mark=*,mark size=1.3pt,solid,thick},
  alphaFive/.style={color=orange!85!black,mark=triangle,mark size=2.2pt,densely dotted,thick},
}
\begin{groupplot}[
  group style={group size=3 by 1,horizontal sep=1.05cm},
  width=0.235\linewidth,height=0.145\textheight,scale only axis=true,
  xlabel={Retained experts},xtick={64,96,128,160,256},
  xmin=56,xmax=264,ymin=0,grid=major,grid style={gray!20},
  tick label style={font=\scriptsize},
  xtick align=inside,xticklabel pos=lower,xticklabel shift=10pt,
  xticklabel style={anchor=base,inner sep=0pt},
  xlabel style={font=\scriptsize,at={(axis description cs:0.5,0)},
    anchor=base,yshift=-19pt,inner sep=0pt},
  title style={font=\small,yshift=3pt},
  legend style={font=\scriptsize,draw=none,at={(0.5,-0.38)},anchor=north,legend columns=4},
  legend cell align=left,
]
\nextgroupplot[title={All-token relative error},ymax=0.51,
  ytick={0,0.1,0.2,0.3,0.4,0.5},scaled y ticks=false,
  legend style={at={(1.13,-0.38)}}]
\addplot[uniformWeight] table[x=keep,y=allUniform] {\transitionerrors};
\addlegendentry{Uniform}
\addplot[alphaZero] table[x=keep,y=all0] {\transitionerrors};
\addlegendentry{$\alpha=0\%$}
\addplot[alphaOne] table[x=keep,y=all1] {\transitionerrors};
\addlegendentry{$\alpha=1\%$}
\addplot[alphaFive] table[x=keep,y=all5] {\transitionerrors};
\addlegendentry{$\alpha=5\%$}
\nextgroupplot[title={Transition relative error},ymax=1.5,
  ytick={0,0.3,0.6,0.9,1.2,1.5},scaled y ticks=false]
\addplot[uniformWeight] table[x=keep,y=closeUniform] {\transitionerrors};
\addplot[alphaZero] table[x=keep,y=close0] {\transitionerrors};
\addplot[alphaOne] table[x=keep,y=close1] {\transitionerrors};
\addplot[alphaFive] table[x=keep,y=close5] {\transitionerrors};
\nextgroupplot[
  title={Held-out responses (\%)},
  xlabel={Weighting scheme},
  ybar stacked,bar width=15pt,bar shift=0pt,
  xmin=0.3,xmax=6,xtick={1,2.5,3.5,4.5,5.5},xticklabels={Unpruned,Uniform,0\%,1\%,5\%},
  ymin=0,ymax=24,ytick={0,5,10,15,20},xmajorgrids=false,
  legend columns=2,
  /tikz/stopLabel/.style={font=\scriptsize,inner sep=1pt,text=blue!55!black},
  /tikz/skipLabel/.style={font=\scriptsize,inner sep=1pt,text=orange!55!black,fill=white,above},
]
\addplot[draw=blue!75!black,fill=blue!25] coordinates
  {(1,0.1208) (2.5,10.8696) (3.5,10.6280) (4.5,1.9324) (5.5,0.1208)};
\addlegendentry{Early stop}
\addplot[draw=orange!85!black,fill=orange!65] coordinates
  {(1,0) (2.5,9.4203) (3.5,3.6232) (4.5,0.7246) (5.5,0)};
\addlegendentry{No reasoning}
\node[stopLabel,above] at (axis cs:1,0.1208) {0.1};
\node[stopLabel] at (axis cs:2.5,5.4348) {10.9};
\node[stopLabel] at (axis cs:3.5,5.3140) {10.6};
\node[stopLabel] at (axis cs:4.5,0.9662) {1.9};
\node[stopLabel,above] at (axis cs:5.5,0.1208) {0.1};
\node[skipLabel] at (axis cs:2.5,20.2899) {9.4};
\node[skipLabel] at (axis cs:3.5,14.2512) {3.6};
\node[skipLabel] at (axis cs:4.5,2.6570) {0.7};
\end{groupplot}
\end{tikzpicture}\par
\caption{Effect of token weighting on Qwen3.8-Flash-Next across 207 held-out RazorCal sessions.
The left and center panels show unweighted relative squared reconstruction error over all
sampled response tokens and at positions predicting the end of reasoning, respectively.
The right panel compares the unpruned model with variants retaining 128 of 512 experts per
layer. Early stops include empty outputs and other responses
that end before both the reasoning transition and the token limit.
No reasoning counts immediate transitions to the answer on prompts without tools.}
\label{fig:closing-transition}
\medskip
\tikzset{
  stageOneError/.style={violet!85!black,mark=triangle,mark size=2pt,dashed},
  purgeError/.style={blue!75!black,mark=*,solid},
  razorError/.style={red!75!black,mark=square*,dashed},
  reapError/.style={green!50!black,mark=triangle*,densely dotted},
  hopeError/.style={orange!85!black,mark=diamond*,dashdotted},
}
\begin{tikzpicture}
\newcommand{\plotErrorColumn}[3]{%
  \addplot[thick,mark size=1.7pt,#3,unbounded coords=jump]
    table[x expr={100*(1-\thisrow{keep}/#1)},y=#2] {\reconstructiondata};%
}
\begin{groupplot}[
  group style={group size=4 by 1,horizontal sep=0.86cm},
  width=0.185\linewidth,height=0.105\textheight,scale only axis=true,
  xlabel={Pruned experts (\%)},
  ymin=0,grid=major,grid style={gray!20},
  tick label style={font=\scriptsize},label style={font=\scriptsize},
  title style={font=\footnotesize},scaled y ticks=false,
  legend style={font=\scriptsize,draw=none},legend cell align=left
]
\nextgroupplot[title={Qwen3.8-Flash-Next},xtick={50,62.5,75,87.5},ylabel={Mean relative error},
  legend to name=reconLegend,legend columns=5]
\pgfplotstableread[row sep=\\]{keep initial final razor reap hope\\
  256 0.0908 0.0799 0.1125 0.1085 0.1572\\
  160 0.2080 0.1843 0.2599 0.2501 0.3319\\
  128 0.2769 0.2481 0.3507 0.3375 0.4282\\
  96 0.3710 0.3407 0.4926 0.4758 0.5704\\
  64 0.5226 0.4883 0.7135 0.6974 0.7958\\
}\reconstructiondata
\plotErrorColumn{512}{initial}{stageOneError}
\addlegendentry{Stage 1}
\plotErrorColumn{512}{final}{purgeError}
\addlegendentry{\methodname{}}
\plotErrorColumn{512}{razor}{razorError}
\addlegendentry{RAZOR}
\plotErrorColumn{512}{reap}{reapError}
\addlegendentry{REAP}
\plotErrorColumn{512}{hope}{hopeError}
\addlegendentry{HOPE}
\nextgroupplot[title={GLM-5.3-Flash},xtick={25,37.5,50,62.5,75}]
\pgfplotstableread[row sep=\\]{keep initial final razor reap hope\\
  216 nan 0.04899 0.09221 0.09293 0.09697\\
  180 nan 0.09353 0.14826 0.14946 0.15691\\
  144 0.1761 0.15819 0.22209 0.22224 0.24089\\
  128 0.2183 0.19611 0.26570 0.26771 0.28637\\
   96 0.3286 0.30046 0.38719 0.38342 0.40892\\
   72 0.4462 0.41430 0.51732 0.51496 0.53463\\
}\reconstructiondata
\plotErrorColumn{288}{initial}{stageOneError}
\plotErrorColumn{288}{final}{purgeError}
\plotErrorColumn{288}{razor}{razorError}
\plotErrorColumn{288}{reap}{reapError}
\plotErrorColumn{288}{hope}{hopeError}
\nextgroupplot[title={DeepSeek-V4.1-Flash},xtick={50,60,70,80}]
\pgfplotstableread[row sep=\\]{keep final razor reap hope\\
  192 0.0490 0.1587 0.1577 0.1213\\
  128 0.1084 0.2919 0.2797 0.2384\\
  96 0.1625 0.4163 0.4055 0.3586\\
  80 0.2008 0.5001 0.4894 0.4254\\
  64 0.2499 0.6136 0.6032 0.5176\\
}\reconstructiondata
\plotErrorColumn{384}{final}{purgeError}
\plotErrorColumn{384}{razor}{razorError}
\plotErrorColumn{384}{reap}{reapError}
\plotErrorColumn{384}{hope}{hopeError}
\nextgroupplot[title={Inkling-2-Small},xtick={50,62.5,75,87.5},ytick={0,0.25,0.5,0.75,1}]
\pgfplotstableread[row sep=\\]{keep initial final razor reap hope\\
  192 0.055 0.054636 0.216402 0.204467 0.273445\\
  128 0.130 0.125498 0.424424 0.395479 0.432054\\
  96 0.195 0.187890 0.565294 0.532713 0.550604\\
  64 0.302 0.288783 0.779856 0.745756 0.786988\\
  48 0.387 0.367963 0.940054 0.901296 0.892169\\
}\reconstructiondata
\plotErrorColumn{384}{initial}{stageOneError}
\plotErrorColumn{384}{final}{purgeError}
\plotErrorColumn{384}{razor}{razorError}
\plotErrorColumn{384}{reap}{reapError}
\plotErrorColumn{384}{hope}{hopeError}
\end{groupplot}
\end{tikzpicture}\par
\smallskip
\pgfplotslegendfromname{reconLegend}\par
\caption{Mean layerwise relative squared reconstruction error on held-out RazorCal response tokens.}
\label{fig:reconstruction-all}
\end{figure*}

\section{Results}
\label{sec:results}

\noindent\textbf{Benchmark accuracy.} At aggressive pruning, \methodname{} outperforms
OptEP, OMP-MoE, RAZOR, REAP, and HOPE in normalized mean accuracy on all four models
(\cref{fig:normalized-mean},\cref{tab:main}).
Stage~1 alone outperforms all evaluated baselines at the reported budgets.
Swap refinement generally yields additional improvements in downstream task retention
(\cref{tab:main}). Appendix~\ref{app:additional-results} reports per-task results
at 50\% pruning (\cref{tab:half}).

\noindent\textbf{Pruning and weighting on GLM-5.3-Flash.} Under \methodname{}, accuracy begins
to decline sharply at a lower pruning rate for GLM-5.3-Flash than for the other
models (\cref{fig:normalized-mean}). We therefore report its per-task scores
at 50\% pruning in \cref{tab:main}. At this budget, functional and uniform
token weighting yield nearly identical normalized mean accuracy on GLM-5.3-Flash.
We hypothesize that the distribution of expert activation frequencies differs
between GLM-5.3-Flash and the other three models.

\noindent\textbf{Layerwise reconstruction error.} We calibrate \methodname{} with
functional token weighting. Even when we weight all response tokens equally at
evaluation, \methodname{} achieves lower held-out reconstruction error than REAP,
RAZOR, and HOPE at every evaluated budget (\cref{fig:reconstruction-all}).
Swap refinement generally reduces error relative to the initial mask.
The shift $\lambda$ was nonzero in 3.8\% of audited relaxation solves.

\noindent\textbf{Reconstruction and task accuracy.} On all three models in
\cref{tab:fidelity}, \methodname{} achieves lower weighted reconstruction error
than Stage~1. However, uniformly averaged reconstruction error and KL divergence
alone are insufficient predictors of task retention. Uniform achieves the lowest
values of both metrics, yet exhibits the lowest downstream task retention of
the three variants.
Uniform trails RAZOR and REAP on Qwen3.8 and DeepSeek but outperforms both on
Inkling and GLM (\cref{tab:main}). Applying functional token weighting to the same joint
selection procedure reverses the ranking on Qwen3.8 and DeepSeek, further extends
the lead on Inkling, and leaves retention nearly unchanged on GLM.

\noindent\textbf{Transition weighting.} We selected $\alpha=1\%$ for all-domain
calibration using held-out RazorCal sessions, independently of downstream benchmark
results. We kept the share small to avoid overcompensating for the rarity of
transition positions. Phase balancing alone ($\alpha=0$) already yields higher task
retention than all evaluated baselines across the four models. Additional transition
weighting produces the largest improvement on Qwen3.8-Flash-Next (\cref{tab:main}).
On this model, early stops and skipped reasoning were less frequent than at
$\alpha=0$, with little change in mean reconstruction error (\cref{fig:closing-transition}).
See Appendix~\ref{app:adaptive-alpha} for an alternative selection rule for $\alpha$.

\section{Conclusion and Discussion}
\label{sec:conclusion}
\methodname{} outperforms all evaluated baselines across four models under
aggressive pruning. Quadratic initialization alone surpasses the baselines,
and reusing $Q$ makes generating masks for additional expert budgets
inexpensive (\cref{tab:calibration-runtime}).

When memory capacity limits deployment, removing expert weights can allow a model
to fit while retaining much of its task performance. Each token still requires
the same expert computation. In practice, fused MoE kernels are often optimized
for specific expert counts per device, constraining the choice of pruning budgets
under a given expert-parallel layout. Calibrating \methodname{} on target-domain data
could guide the choice of experts to retain for a given task and memory budget.

Our results suggest that the importance of a token position for task retention
depends on its role in the response (\cref{tab:fidelity,fig:closing-transition}).
We hypothesize that preserving the model's ability to complete its reasoning
and transition to a final answer matters more than faithfully reconstructing
a typical intermediate reasoning step. A missed transition can leave an
otherwise correct solution unreported.

\methodname{} could also initialize a smaller MoE student for knowledge distillation or
domain-specific mid-training~\citep{ovadia2026mist}, inheriting the retained experts and
their pretrained weights before adapting to a target distribution.

Our findings suggest that further improvements in task retention may be possible
through alternative functional token weighting schemes. The explicit reconstruction
objective of \methodname{} allows such schemes to be explored independently of
the optimization procedure.

\bibliographystyle{icml2027}
\bibliography{refs}

\clearpage
\appendix
\section{Target-Domain Calibration}
\label{app:domain-pruning}

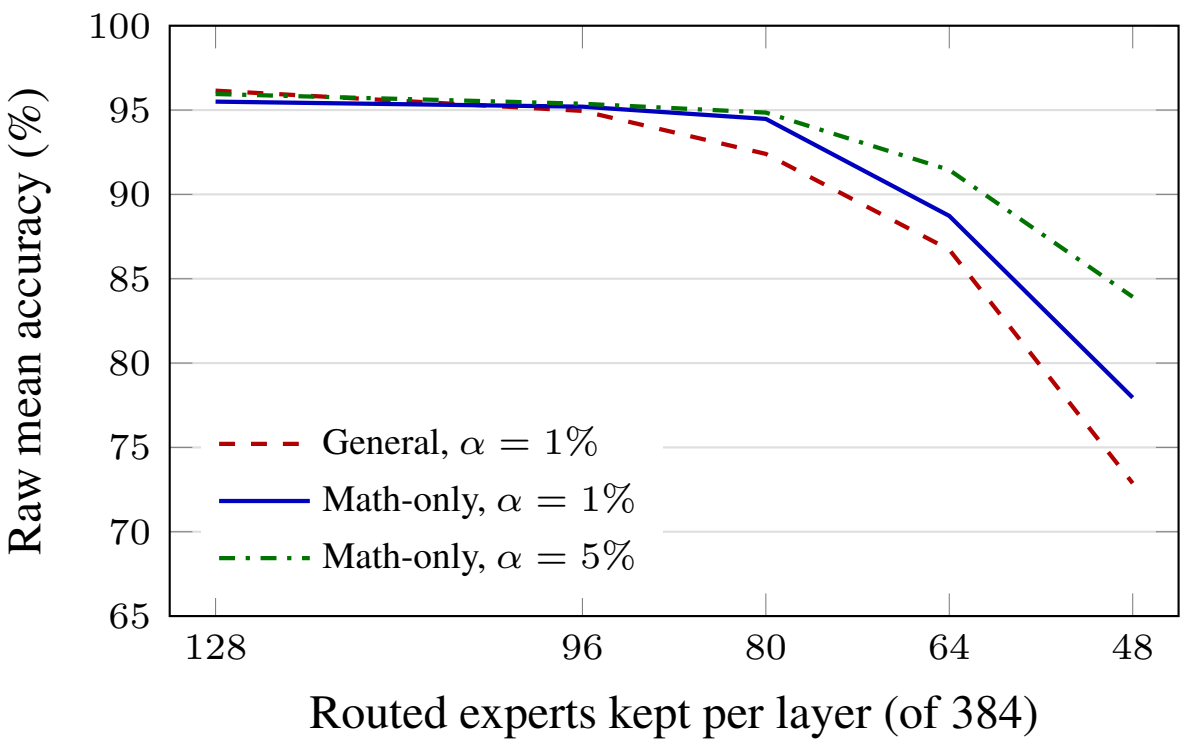
\begin{figure}[!htbp]
\centering
\begin{tikzpicture}
\begin{axis}[
  every axis plot/.append style={mark=none,thick},
  width=\linewidth,height=0.24\textheight,
  xlabel={Routed experts kept per layer (of 384)},
  ylabel={Raw mean accuracy (\%)},
  x dir=reverse,xmin=44,xmax=132,xtick={48,64,80,96,128},
  ymin=65,ymax=100,ytick={65,70,75,80,85,90,95,100},
  ymajorgrids,grid style={gray!25},
  label style={font=\small},tick label style={font=\scriptsize},
  legend pos=south west,legend cell align=left,
  legend style={font=\scriptsize,draw=none}
]
\addplot[red!70!black,dashed] table[row sep=\\,x=keep,y=avg] {keep avg lo hi\\
    128 96.15  92.9 98.6\\
     96 94.95  91.5 97.6\\
     80 92.4   87.4 96.5\\
     64 86.725 80.9 92.0\\
     48 72.875 65.7 79.7\\};
\addlegendentry{General, $\alpha=1\%$}
\addplot[blue!75!black,solid] table[row sep=\\,x=keep,y=avg] {keep avg lo hi\\
    128 95.5   92.4 97.9\\
     96 95.2   91.7 97.4\\
     80 94.475 91.3 97.0\\
     64 88.725 83.8 92.9\\
     48 77.95  71.8 83.8\\};
\addlegendentry{Math-only, $\alpha=1\%$}
\addplot[green!45!black,dashdotted] table[row sep=\\,x=keep,y=avg] {keep avg lo hi\\
    128 95.95  92.8 98.3\\
     96 95.375 92.1 97.6\\
     80 94.85  91.9 97.2\\
     64 91.45  87.0 95.1\\
     48 83.925 78.1 88.9\\};
\addlegendentry{Math-only, $\alpha=5\%$}
\end{axis}
\end{tikzpicture}
\caption{ Mean accuracy by expert budget and calibration set. Each point
averages the accuracies on MATH-500, GSM8K, AIME'25, and AIME'26
with equal weight for each benchmark (\cref{tab:deepseek-math-domain}).
The normalized mean in \cref{tab:main} first expresses each score as a percentage
of the corresponding unpruned score.}
\label{fig:deepseek-domain-retention}
\end{figure}

We tested whether calibrating on a target domain improves task retention in
that domain after pruning. We chose mathematics as our test case and selected
DeepSeek-V4.1-Flash masks using either the full RazorCal calibration set or
its math subset. For this analysis, we supplement MATH-500 and AIME'26
(\cref{tab:setup-benchmarks}) with GSM8K~\citep{cobbe2021gsm8k} and
AIME'25~\citep{zhang2025aime}.
Under aggressive pruning, calibrating on the target domain preserved more of
the model's mean math accuracy than general calibration at the same transition
share (\cref{tab:deepseek-math-domain}). With the same math-only calibration
set, increasing $\alpha$ delayed the sharp decline in accuracy until fewer
experts remained (\cref{fig:deepseek-domain-retention}).

\begin{table*}[!tp]
\centering
\caption{\methodname{} accuracy (\%) on DeepSeek-V4.1-Flash by calibration set and
transition share $\alpha$.}
\label{tab:deepseek-math-domain}
\small
\setlength{\tabcolsep}{3pt}
\begin{tabular*}{\linewidth}{@{\extracolsep{\fill}}llrrrrrr@{}}
\toprule
 & & & \multicolumn{5}{c}{Routed experts kept per layer ($M$ of 384)} \\
\cmidrule(l){4-8}
Benchmark & Calibration & $\alpha$ & 128 & 96 & 80 & 64 & 48 \\
\midrule
MATH-500 & General & 1\% & 97.2 & 96.4 & 95.6 & 91.8 & 79.7 \\
 & Math-only & 1\% & 96.7 & 96.1 & 95.6 & 91.3 & 85.7 \\
 & Math-only & 5\% & 97.0 & 96.4 & 95.7 & 94.2 & 91.0 \\
\midrule
GSM8K & General & 1\% & 94.8 & 92.9 & 90.7 & 85.1 & 76.0 \\
 & Math-only & 1\% & 93.6 & 91.0 & 90.2 & 84.5 & 73.6 \\
 & Math-only & 5\% & 93.9 & 91.4 & 90.4 & 86.6 & 73.8 \\
\midrule
AIME'26 & General & 1\% & 93.8 & 93.8 & 91.2 & 86.7 & 70.0 \\
 & Math-only & 1\% & 94.2 & 95.4 & 93.8 & 88.3 & 75.8 \\
 & Math-only & 5\% & 95.0 & 95.4 & 95.4 & 90.0 & 83.8 \\
\midrule
AIME'25 & General & 1\% & 98.8 & 96.7 & 92.1 & 83.3 & 65.8 \\
 & Math-only & 1\% & 97.5 & 98.3 & 98.3 & 90.8 & 76.7 \\
 & Math-only & 5\% & 97.9 & 98.3 & 97.9 & 95.0 & 87.1 \\
\bottomrule

\end{tabular*}
\end{table*}

\section{Adaptive Alpha Selection}
\label{app:adaptive-alpha}

Here we explore an adaptive alternative to the fixed transition share
$\alpha=1\%$ used in the main experiments.
For a given expert budget $M$, we seek the smallest transition share $\alpha$ for
which every layer reconstructs positions that predict the end of reasoning at least
as well, on average, as it reconstructs the reasoning and answer phases.
We estimate this share from the Stage~1 surrogate in \cref{eq:surrogate}.

For layer $\ell$ and relaxed deletion mask $m$, let $L_{\ell,p}(m)=m^\top Q_{\ell,p}m$,
where $Q_{\ell,p}$ averages the pairwise surrogate over tokens in phase $p$.
Write $C_\ell=L_{\ell,\mathrm{close}}$ for
the transition loss and $R_\ell=(L_{\ell,\mathrm{think}}+L_{\ell,\mathrm{ans}})/2$
for the equally weighted mean of the other phases. Each trial share gives a mask
$m_\ell(\alpha)$ and a loss gap $g_\ell(\alpha)$,
\begin{align*}
  m_\ell(\alpha) &\in
  \argmin_{\substack{m\in[0,1]^E\\\mathbf1^\top m=E-M}}
    (1-\alpha)R_\ell(m)+\alpha C_\ell(m),\\
  g_\ell(\alpha) &= C_\ell(m_\ell(\alpha))-R_\ell(m_\ell(\alpha)).
\end{align*}
The gap is nonincreasing in $\alpha$, as follows by adding the optimality
inequalities for two trial shares. If the shift $\lambda I$ is fixed across
trial shares, its contributions cancel in the same argument.
Once a layer satisfies $g_\ell(\alpha)\le 0$,
it therefore satisfies the criterion at every larger share. When all layers
admit a feasible share, the shared threshold is
\[
  \alpha^\star(M)=\max_\ell\,\min\{\alpha\in[0,1]:g_\ell(\alpha)\le0\}.
\]
If $g_\ell(0)\le 0$, the layer's threshold is zero. Otherwise, we increase
$\alpha$ until the gap is nonpositive, then refine the threshold by bisection.
Each trial reuses the stored phase matrices.

\begin{figure}[!ht]
\centering
\begin{tikzpicture}
\begin{axis}[
  width=\linewidth,height=0.22\textheight,
  xlabel={Routed experts kept per layer (of 384)},ylabel={Shared $\alpha$ (\%)},
  xmin=20,xmax=204,xtick={32,48,64,80,96,128,192},
  ymin=0,ymax=14,ytick={0,3,6,9,12},ymajorgrids,grid style={gray!25},
  label style={font=\small},tick label style={font=\scriptsize},
  legend pos=north east,legend style={font=\scriptsize,draw=none},
  legend cell align=left,
  every node near coord/.append style={font=\scriptsize,inner sep=1pt,
    /pgf/number format/fixed,/pgf/number format/precision=2}
]
\addplot[blue!75!black,thick,domain=32:128,samples=80,forget plot] {1.93+308/x};
\addplot[red!70!black,thick,dashed,domain=32:192,samples=80,forget plot] {0.60+144/x};
\addplot[blue!75!black,only marks,mark=*,mark size=1.8pt,
  nodes near coords,point meta=y,nodes near coords align=above]
  coordinates {(32,12.00) (48,7.50) (64,6.75) (80,5.75) (96,5.25) (128,4.62)};
\addlegendentry{Math-only}
\addplot[red!70!black,only marks,mark=square*,mark size=1.8pt,
  nodes near coords,point meta=y,nodes near coords align=below]
  coordinates {(32,5.25) (48,3.63) (64,2.75) (80,2.12) (96,1.69) (128,2.12) (192,1.56)};
\addlegendentry{General}
\end{axis}
\end{tikzpicture}
\caption{Shared Stage~1 transition share for DeepSeek-V4.1-Flash under math-only
and general calibration. Points show the thresholds found by bisection. Curves
show fits of the form $a+b/M$, where $M$ is the number of retained experts per layer.}
\label{fig:deepseek-math-alpha}
\end{figure}
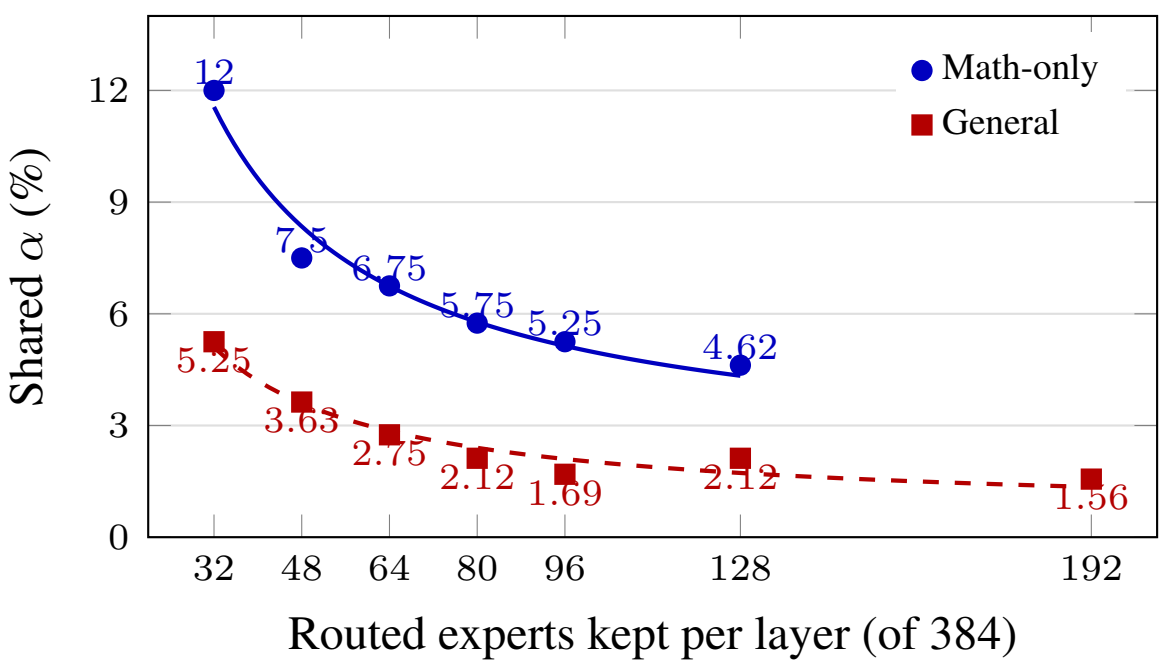

\paragraph{Experimental results.}
On DeepSeek-V4.1-Flash, tighter expert budgets generally required a larger
transition share. Math-only calibration also required a larger share than general
calibration at every matched budget (\cref{fig:deepseek-math-alpha}).
In the fixed-share experiments, the larger transition share improved mean math
accuracy most under aggressive pruning (\cref{tab:deepseek-math-domain}).
Once the phase matrices were available, searching all tested budgets took a few
minutes on a single CPU core for DeepSeek-V4.1-Flash.

\section{Hardware, Calibration Runtime, and Memory}
\label{app:hardware}

\noindent\textbf{Runtime.} \Cref{tab:calibration-runtime} reports the cost of
retaining $M$ routed experts per layer. End-to-end costs include generating
RazorCal responses with the unpruned model. With these responses already
available, the mask-only cost covers construction of $Q$ (Stage~1), solving
the convex relaxation, and greedy swap refinement (Stage~2).

\begin{table*}[!t]
\centering
\caption{Cost of producing one \methodname{} mask at 75\% pruning on a single
eight-GPU node. Stage~2 timings reflect random subsampling of calibration
tokens at a rate of 1:50.}
\label{tab:calibration-runtime}
\footnotesize
\setlength{\tabcolsep}{2pt}
\begin{tabular*}{\textwidth}{@{\extracolsep{\fill}}l*{10}{r}@{}}
\toprule
\multirow{2}{*}{Model} & \multirow{2}{*}{$M$}
 & \multicolumn{4}{c}{Wall time by step} & \multicolumn{2}{c}{End to end}
 & \multicolumn{2}{c}{Mask only} & \multirow{2}{*}{\shortstack[r]{Stage~1\\share}} \\
\cmidrule(lr){3-6}\cmidrule(lr){7-8}\cmidrule(lr){9-10}
 & & Generation (min) & Stage~1 (min) & Solver (s) & Stage~2 (min)
 & min & GPU-h & min & GPU-h & \\
\midrule
Qwen3.8-Flash-Next     & 128 & 62 &  49 & 3.7 & 2.8 & 114 & 15.2 &  52 &  6.9 & 43\% \\
DeepSeek-V4.1-Flash    &  96 & 48 & 105 & 2.8 & 8.5 & 162 & 21.6 & 113 & 15.1 & 65\% \\
Inkling-2-Small        &  96 & 26 & 127 & 2.2 & 3.6 & 157 & 20.9 & 131 & 17.4 & 81\% \\
GLM-5.3-Flash          &  72 & 46 & 144 & 0.8 & 7.1 & 197 & 26.3 & 151 & 20.1 & 73\% \\
\bottomrule
\end{tabular*}
\end{table*}

\noindent\textbf{Memory.} \Cref{tab:inference-memory} estimates memory after physical
pruning. Host RAM covers the pinned lookup tables, whose sizes are independent
of the expert budget. The GPU total includes shared weights, retained experts,
the KV cache, and auxiliary model weights where used. It excludes the vision encoder,
activations, CUDA graphs, and weight-loading overhead.
For GLM, we use the \href{https://huggingface.co/zai-org/GLM-5.3-Flash/tree/46a050bec13002ad29ee795c16e61cf4fa3c4a9c}{native FP8 checkpoint}.

\begin{table}[!ht]
\centering
\caption{Inference memory (GiB) for one 100k-token sequence with $M$
routed experts retained per layer. Each model's first row is unpruned.}
\label{tab:inference-memory}
\footnotesize
\renewcommand{\arraystretch}{0.86}
\setlength{\aboverulesep}{1.5pt}
\setlength{\belowrulesep}{1.5pt}
\setlength{\tabcolsep}{2pt}
\begin{tabular*}{\columnwidth}{@{\extracolsep{\fill}}lrrrr@{}}
\toprule
 & & \multicolumn{1}{c}{Host} & \multicolumn{2}{c}{GPU memory} \\
\cmidrule(lr){3-3}\cmidrule(l){4-5}
Model & $M$ & RAM & Weights & Total \\
\midrule
\multirow{6}{*}{\shortstack[l]{Qwen3.8-Flash-Next\\4 GPUs, BF16}}
 & 512 & \multirow{6}{*}{95.4} & 234.2 & 245.3 \\
 & 256 & & 121.7 & 132.8 \\
 & 160 & &  79.5 &  90.6 \\
 & 128 & &  65.5 &  76.5 \\
 &  96 & &  51.4 &  62.4 \\
 &  64 & &  37.3 &  48.4 \\
\midrule
\multirow{7}{*}{\shortstack[l]{GLM-5.3-Flash\\4 GPUs, FP8}}
 & 288 & \multirow{7}{*}{0.0} & 297.7 & 309.2 \\
 & 216 & & 226.9 & 238.3 \\
 & 180 & & 191.4 & 202.8 \\
 & 144 & & 156.0 & 167.4 \\
 & 128 & & 140.2 & 151.6 \\
 &  96 & & 108.7 & 120.1 \\
 &  72 & &  85.1 &  96.5 \\
\midrule
\multirow{6}{*}{\shortstack[l]{DeepSeek-V4.1-Flash\\4 GPUs, FP4 experts}}
 & 384 & \multirow{6}{*}{188.8} & 278.1 & 289.1 \\
 & 192 & & 143.6 & 154.6 \\
 & 128 & &  98.8 & 109.8 \\
 &  96 & &  76.4 &  87.3 \\
 &  80 & &  65.2 &  76.2 \\
 &  64 & &  54.0 &  64.9 \\
\midrule
\multirow{6}{*}{\shortstack[l]{Inkling-2-Small\\4 GPUs\\NVFP4/FP8 experts}}
 & 384 & \multirow{6}{*}{0.0} & 362.7 & 369.4 \\
 & 192 & & 187.5 & 194.3 \\
 & 128 & & 129.2 & 135.9 \\
 &  96 & & 100.0 & 106.8 \\
 &  64 & &  70.8 &  77.6 \\
 &  48 & &  56.2 &  63.0 \\
\bottomrule
\end{tabular*}
\end{table}

\section{Additional Pruning Results}
\label{app:additional-results}

\Cref{tab:half} compares each unpruned model's per-task accuracy with the results
of \methodname{}, RAZOR, REAP, and HOPE at 50\% pruning.

\noindent\textbf{Normalized accuracy.} To compute the normalized mean, we express
each score as a percentage of the unpruned model's score on the same benchmark
and average these percentages across all seven benchmarks. The reported error
is half the width of the 95\% confidence interval for this mean.

\begin{table*}[!tp]
\centering
\caption{Benchmark accuracy (\%) before and after pruning 50\% of routed experts per layer.
The normalized mean, confidence intervals and boldface follow \cref{tab:main}.}
\label{tab:half}
  \fontsize{9pt}{10pt}\selectfont
  \renewcommand{\scoreerror}[1]{\,\(\pm\)#tables/nqp_half.tex}%
  \renewcommand{\arraystretch}{0.85}%
  \setlength{\tabcolsep}{2.8pt}%
  \begin{tabular}{@{}>{\cellcolor{white}}l>{\cellcolor{white}}rl*{8}{r}@{}}
  \toprule
  Model & Kept & \makebox[7em][l]{Method} & MATH-500 & AIME'26 & LCB v6 & HumanEval+ & IFEval & IFBench & SuperGPQA & \shortstack[r]{Normalized\\mean} \\
  \midrule
   & 512 & Unpruned & 99.1 & 94.2 & 79.4 & 95.1 & 91.1 & 83.7 & 69.8 & 100.0 \\
\addlinespace[1pt]
\rowcolor{purgeRow} & 256 & \methodname{} & 98.8 & 94.2 & 80.7 & 93.3 & 86.9 & 83.7 & 47.6 & 94.7\scoreerror{1.8} \\
 &  & RAZOR & \textbf{99.0} & \textbf{95.4} & 82.9 & \textbf{95.1} & \textbf{87.1} & \textbf{84.0} & 48.9 & \textbf{95.9}\scoreerror{1.7} \\
 &  & REAP & 98.9 & 94.6 & 82.7 & \textbf{95.1} & 85.6 & 82.0 & 48.4 & 95.1\scoreerror{1.7} \\
\multirow{-5}{*}{\shortstack[l]{Qwen\\3.8-Flash-Next}} &  & HOPE & 98.4 & 94.6 & \textbf{84.7} & 93.3 & 83.7 & 79.3 & \textbf{50.5} & 94.8\scoreerror{1.8} \\
\midrule
 & 288 & Unpruned & 97.6 & 85.0 & 70.0 & 94.5 & 91.3 & 67.7 & 69.5 & 100.0 \\
\addlinespace[1pt]
\rowcolor{purgeRow} & 144 & \methodname{} & \textbf{97.4} & \textbf{83.8} & \textbf{62.0} & \textbf{92.7} & \textbf{57.5} & \textbf{50.0} & \textbf{43.6} & \textbf{83.5}\scoreerror{2.7} \\
 &  & RAZOR & 96.2 & 75.4 & 54.9 & 86.6 & 37.0 & 31.7 & 38.5 & 71.4\scoreerror{2.7} \\
 &  & REAP & 96.5 & 75.8 & 56.9 & 90.9 & 42.0 & 35.0 & 38.6 & 74.1\scoreerror{2.9} \\
\multirow{-5}{*}{\shortstack[l]{GLM\\5.3-Flash}} &  & HOPE & 95.3 & 65.8 & 41.3 & 89.0 & 33.5 & 27.7 & 33.1 & 64.8\scoreerror{2.9} \\
\midrule
 & 384 & Unpruned & 97.3 & 97.5 & 88.0 & 95.1 & 96.1 & 77.7 & 70.9 & 100.0 \\
\addlinespace[1pt]
\rowcolor{purgeRow} & 192 & \methodname{} & 97.2 & 94.2 & \textbf{87.0} & \textbf{94.5} & 87.4 & \textbf{82.0} & 56.9 & 95.9\scoreerror{1.8} \\
 &  & RAZOR & \textbf{98.3} & \textbf{96.2} & 86.9 & 93.9 & 89.8 & 81.3 & 59.2 & 97.0\scoreerror{1.6} \\
 &  & REAP & 97.9 & \textbf{96.2} & 86.7 & \textbf{94.5} & 90.8 & \textbf{82.0} & 59.0 & \textbf{97.2}\scoreerror{1.6} \\
\multirow{-5}{*}{\shortstack[l]{DeepSeek\\V4.1-Flash}} &  & HOPE & 97.9 & 94.6 & 81.1 & 93.3 & \textbf{91.9} & 80.7 & \textbf{59.6} & 95.9\scoreerror{1.6} \\
\midrule
 & 384 & Unpruned & 98.6 & 95.8 & 84.4 & 95.1 & 93.2 & 77.7 & 69.7 & 100.0 \\
\addlinespace[1pt]
\rowcolor{purgeRow} & 192 & \methodname{} & \textbf{98.7} & \textbf{96.2} & \textbf{82.9} & \textbf{93.9} & 87.1 & \textbf{80.0} & \textbf{54.4} & \textbf{96.0}\scoreerror{1.7} \\
 &  & RAZOR & 98.0 & 93.8 & 71.3 & 93.3 & \textbf{87.4} & 74.0 & 53.9 & 92.3\scoreerror{1.9} \\
 &  & REAP & 98.2 & 92.9 & 69.9 & \textbf{93.9} & 86.9 & 74.0 & 52.1 & 91.6\scoreerror{1.9} \\
\multirow{-5}{*}{\shortstack[l]{Inkling\\2-Small}} &  & HOPE & 95.7 & 80.0 & 62.4 & 92.1 & 87.1 & 69.0 & 53.9 & 87.3\scoreerror{2.3} \\
\bottomrule
\space
  \end{tabular}
\end{table*}

\noindent\textbf{Quadratic initialization.} For DeepSeek-V4.1-Flash,
\cref{tab:initial-overlap} compares the Stage~1 mask $s$ with the final mask $s^*$
at each budget. Their overlap $s^\top s^*/M$ is the fraction of retained experts
shared by both masks.

\begin{table}[!htbp]
\centering
\caption{DeepSeek-V4.1-Flash with $M$ experts retained per layer. We average
mask overlap and held-out relative squared error over all MoE layers.
The error uses the token weights in \cref{eq:closing-loss} with $\alpha=1\%$.}
\label{tab:initial-overlap}
\footnotesize
\setlength{\tabcolsep}{2pt}
\begin{tabular*}{\columnwidth}{@{\extracolsep{\fill}}rrrr@{}}
\toprule
\multirow{2}{*}{$M$} & \multirow{2}{*}{Overlap (\%) $\uparrow$}
& \multicolumn{2}{c}{Weighted reconstruction error $\downarrow$} \\
\cmidrule(lr){3-4}
 & & Stage~1 & Final \\
\midrule
192 & 96.6 & 0.0615 & 0.0615 \\
128 & 96.0 & 0.1349 & 0.1342 \\
 96 & 94.4 & 0.2026 & 0.2005 \\
 80 & 93.6 & 0.2503 & 0.2459 \\
 64 & 92.5 & 0.3089 & 0.3016 \\
\bottomrule
\end{tabular*}
\end{table}

\section{SuperGPQA Sampling}
\label{app:supergpqa-sampling}

We evaluate on a fixed subset of 2,000 questions drawn from the 26,529 questions
in SuperGPQA. We stratify by discipline, assigning each discipline a sample size
proportional to its representation in the full dataset, rounded to the nearest
integer (\cref{tab:supergpqa-sampling}). Within each discipline, we sample
uniformly without replacement using a fixed random seed (0).

All methods are evaluated on the same questions, with one response per question,
enabling paired comparisons. Although we stratify only by discipline, the
resulting subset covers all 72 fields and 285 subfields.

\begin{table}[!htbp]
\centering
\caption{Distribution of SuperGPQA questions by discipline in the full dataset
and evaluation subset.}
\label{tab:supergpqa-sampling}
\footnotesize
\setlength{\tabcolsep}{3pt}
\begin{tabular*}{\columnwidth}{@{\extracolsep{\fill}}lrrr@{}}
\toprule
Discipline          & Full set & Share & Subset \\
\midrule
Science             & 9,838 & 37.1\% & 742 \\
Engineering         & 7,892 & 29.7\% & 595 \\
Medicine            & 2,755 & 10.4\% & 208 \\
Literature and Arts & 1,676 &  6.3\% & 126 \\
Economics           &   873 &  3.3\% &  66 \\
History             &   674 &  2.5\% &  51 \\
Law                 &   656 &  2.5\% &  49 \\
Management          &   501 &  1.9\% &  38 \\
Agronomy            &   485 &  1.8\% &  37 \\
Education           &   484 &  1.8\% &  36 \\
Philosophy          &   347 &  1.3\% &  26 \\
Military Science    &   205 &  0.8\% &  15 \\
Sociology           &   143 &  0.5\% &  11 \\
\midrule
\textbf{Total} & \textbf{26,529} & \textbf{100\%} & \textbf{2,000} \\
\bottomrule
\end{tabular*}
\end{table}

\end{document}